\documentclass[letterpaper]{article} 
\usepackage{aaai2027}  
\usepackage[hyphens]{url}  
\usepackage{graphicx} 
\usepackage{natbib}  
\usepackage{caption} 
\usepackage{algorithm}
\usepackage{algorithmic}

\usepackage{amsfonts}
\usepackage{amssymb}
\usepackage{amsmath}
\usepackage{newfloat}
\usepackage{listings}
\DeclareCaptionStyle{ruled}{labelfont=normalfont,labelsep=colon,strut=off} 
\floatstyle{ruled}
\newfloat{listing}{tb}{lst}{}
\floatname{listing}{Listing}

\usepackage{booktabs}

\title{PointLUT: Point-Conditioned Flow Matching for 3D LUT-Based Photorealistic Style Transfer}
\author {
    Yifan Wang,
    Zhixiang Hao,
    Yu Wang\corresponding,
    Congchao Zhu
}
\affiliations {
    Honor Device Co., Ltd. \\
    wyf141060@163.com, \{haozhixiang, wangyu24, zhucongchao\}@honor.com
}

\begin{document}

\maketitle

\begin{abstract}
    Photorealistic Style Transfer inherently struggles with the trade-off between aggressive color stylization and strict structural preservation. While 3D Lookup Tables (LUTs) offer real-time efficiency, existing LUT generation methods rely on spatial encoders that entangle structural semantics with pure color statistics, and often distort authentic color distributions during image resizing. To overcome these limitations, we propose PointLUT, a novel generative framework that reformulates condition extraction and LUT prediction. First, we conceptualize images as unordered color point clouds via random pixel sampling. This position-agnostic architecture explicitly decouples color from spatial priors, utilizing a learnable latent-query mechanism to extract macroscopic global stats and fine-grained sequence tokens. Second, we introduce a Dual-Conditioned 3D Diffusion Transformer (DiT) driven by Flow Matching. By treating the LUT as a native volumetric structure, our model seamlessly integrates these dual-level conditions to predict the LUT residual as a velocity field, enabling high-fidelity, single-step inference with interpretable, cluster-aware color control. Extensive experiments demonstrate that PointLUT significantly outperforms state-of-the-art approaches, successfully resolving the stylization-structure trade-off to deliver robust, real-time, and artifact-free high-resolution stylization.
\end{abstract}

\section{Introduction}
\label{sec:intro}

Photorealistic Style Transfer (PST) aims to transfer the color palette of a reference image to a target image while strictly preserving structural integrity. While direct image-to-image generative models are widely explored \cite{brooksInstructPix2PixLearningFollow2023, huInstructImagenImageGeneration, kulikovFlowEditInversionFreeTextBased, guoLumiVideoIntelligentAgentic2026}, they often incur heavy computational costs \cite{mengSDEditGuidedImage2021} and risk structural degradation \cite{yangACIDStyleAdaptiveCondition}. Consequently, 3D Lookup Tables (LUTs) have emerged as a highly efficient alternative. By performing pixel-independent color transformations without spatial receptive fields, 3D LUTs inherently prevent spatial artifacts while offering high non-linear expressiveness and negligible inference latency \cite{linAdaCMAdaptiveColorMLP2023}.

Despite their inference efficiency, generating optimal LUTs remains challenging. First, during condition extraction, traditional spatial encoders entangle structural semantics with color statistics, biasing the extracted conditions towards the reference's spatial layout and causing inaccurate color mappings \cite{wangMultimodal3DLUT2026}. Furthermore, spatial interpolation during conventional image resizing distorts the original discrete color distribution, further degrading accuracy. Second, although recent generative approaches extract multi-scale features \cite{chenNLUTNeuralbased3D2023}, they typically aggregate them into unified representations. This fails to distinguish macroscopic color statistics from fine-grained color details, limiting precise controllability. Additionally, existing diffusion-based methods rely on computationally expensive multi-step denoising \cite{shinVideoColorGrading2025}, contradicting the real-time motivation of LUTs.

To address these issues, we propose PointLUT, a novel framework reformulating condition extraction and LUT generation. First, treating images as unordered color point clouds, we employ random sampling instead of spatial resizing to mitigate spatial semantic leakage and preserve authentic color distributions. Second, we design a Dual-Conditioned Diffusion Transformer \cite{peeblesScalableDiffusionModels2023} (DiT) operating directly in the 3D LUT domain. By patchifying the 3D LUT, we integrate extracted features into macroscopic Global Stats and fine-grained Sequence Tokens for precise color guidance. Finally, we formulate LUT generation as a continuous Ordinary Differential Equation (ODE) via Flow Matching \cite{lipmanFLOWMATCHINGGENERATIVE2023}. Predicting the LUT residual as the velocity field enables high-fidelity single-step inference.

Extensive experiments demonstrate that PointLUT significantly outperforms state-of-the-art methods. Our main contributions are:
\begin{itemize}
    \item Position-Agnostic Feature Representation: We treat images as unordered color point clouds and utilize random sampling with a latent-query architecture. This mitigates spatial semantic leakage and preserves authentic color distributions for artifact-free stylization.
    \item Dual-Conditioned 3D DiT: We design a task-specific DiT driven by macroscopic Global Stats and fine-grained Sequence Tokens, enabling interpretable control over local color remapping.
    \item Single-Step ODE Generation via Flow Matching: By directly predicting the LUT residual as the velocity field, our method achieves high-fidelity single-step inference, ensuring real-time efficiency and superior performance.
\end{itemize}

\section{Related Work}
\label{sec:related}
\subsection{Photorealistic Style Transfer}
Early PST approaches relied on aligning global statistical properties \cite{reinhardColorTransferImages2001, pitieNdimensionalProbabilityDensity2005}, but often struggle to accurately transfer colors in complex scenarios, causing unnatural visual artifacts. To incorporate semantic awareness, deep learning methods leveraged pre-trained vision encoders \cite{simonyanVeryDeepConvolutional2015, tanEfficientnetRethinkingModel2019}. For instance, AdaIN \cite{huangArbitraryStyleTransfer2017} and SANet \cite{parkArbitraryStyleTransfer2019} improve latent feature fusion via statistical alignment and attention mechanisms, respectively. Although elevating stylization quality, their dense spatial processing imposes severe computational constraints, making them computationally prohibitive for high-resolution images. To address this bottleneck and achieve real-time performance, alternative paradigms shifted toward efficient spatial mapping functions, such as bilateral grids \cite{xiaJointBilateralLearning2020} or local affine transformations \cite{kangPhotorealisticImageStyle2024}. Once estimated, these approaches apply simple operations at the original resolution. Nevertheless, these mapping mechanisms inherently possess limited expressive capacity, restricting their ability to model intricate and non-linear color transformations.

\subsection{3D LUTs for Color Mapping and Stylization}
3D LUTs are fundamental data structures for color mapping. The foundational framework by \citet{zengLearningImageadaptive3D2020} pioneered integrating deep learning with 3D LUTs by employing a CNN to predict weights for linearly fusing learnable basis LUTs. This basis-fusion paradigm sparked various structural optimizations, such as adaptive sampling \cite{yangAdaIntLearningAdaptive2022}, component decoupling \cite{yangSepLUTSeparableImageAdaptive2022}, and compressed representations \cite{zhangCLUTNetLearningAdaptively2022}. Building upon these successes, NLUT \cite{chenNLUTNeuralbased3D2023} adapted this paradigm to PST, while SALUT \cite{gongSALUTSpatialAdaptive2025} extended it to a 4D LUT with spatial guidance maps. However, since the basis LUTs are fixed after training, the expressible style space is strictly confined to their linear subspace, severely limiting generalization for complex, out-of-distribution styles. To bypass fixed bases, alternative approaches leverage Multi-Layer Perceptrons (MLPs) for dynamic color mapping. For example, CSRNet \cite{liuVeryLightweightPhoto2023} predicts pixel-wise mappings directly, whereas AdaCM \cite{linAdaCMAdaptiveColorMLP2023} utilizes meta-learning to dynamically generate MLP weights. Nevertheless, these MLP-based frameworks formulate color mapping as an independent point-wise task, inherently overlooking local proximity within the color gamut and making the generated LUTs prone to local discontinuities.

\subsection{Diffusion-based LUT Generation}
Diffusion models\cite{hoDenoisingDiffusionProbabilistic2020, songDenoisingDiffusionImplicit2021} and Flow Matching \cite{lipmanFLOWMATCHINGGENERATIVE2023} have achieved remarkable success in high-fidelity synthesis. Inspired by this, recent studies have attempted to apply these generative frameworks directly to the LUT domain. Treating the entire 3D LUT as a holistic generative target inherently preserves local color proximity compared to traditional point-wise estimations. In PST, D-LUT \cite{liDLUTPhotorealisticStyle2025} pioneered generating 3D LUTs via score-based diffusion. However, this instance-based approach optimizes the LUT for a single style image, requiring costly retraining for new styles, ignoring content characteristics, and lacking fine-grained control over generation details. To adapt to arbitrary content-style pairs, DLUT-VCG \cite{shinVideoColorGrading2025} introduces conditional generation by reshaping the 3D LUT into a 2D grid for latent diffusion. Nevertheless, this introduces two critical flaws. First, relying on a unified visual feature difference as the condition fails to decouple macroscopic and fine-grained control, and entangles spatial structural semantics, interfering with the inherently spatial-independent nature of 3D LUTs. Second, flattening a 3D LUT into a 2D grid irreversibly disrupts the local color smoothness and adjacency inherent in its native 3D topology. To bypass these limitations, we extract position-agnostic representations and directly model the LUT in its native 3D structure via sequence modeling, ensuring precise color control while preserving structural coherence.

\begin{figure*}[t]
    \centering
    \includegraphics[width=\textwidth]{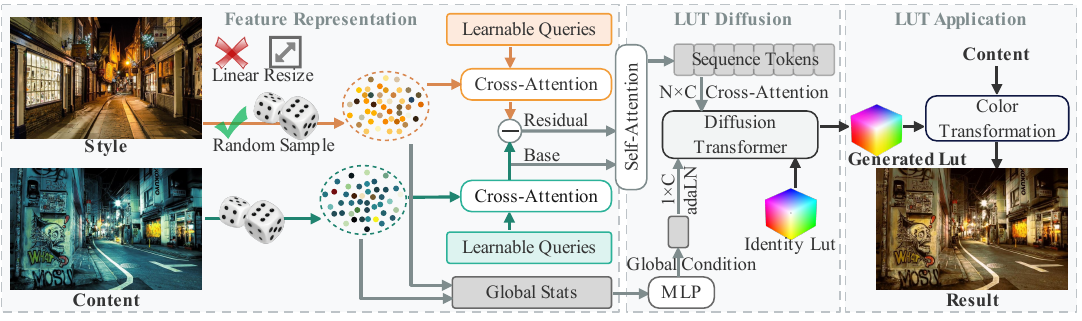}
    \caption{Overview of the PointLUT framework. Feature Representation: Input images are randomly sampled into color point clouds, allowing a latent-query architecture to extract macroscopic global stats and fine-grained sequence tokens. LUT Diffusion: These representations modulate a dual-conditioned DiT to predict a 3D LUT via single-step Flow Matching. LUT Application: The generated LUT is applied to the full-resolution content image for highly efficient color transformation.}
    \label{fig:framework}
\end{figure*}

\section{Method}
\label{sec:method}

The overall framework of our proposed PointLUT is illustrated in Figure \ref{fig:framework}. Given a content image $I_c$ and a style image $I_s$, we aim to generate a 3D LUT that transfers the color palette of $I_s$ to $I_c$ without altering its spatial structure. The framework consists of three main stages: (1) Position-Agnostic Feature Representation, which models images as unordered color point clouds to extract dual-level representations (global stats and sequence tokens) free from spatial entanglement; (2) Dual-Conditioned LUT Generation, where a DiT predicts the 3D LUT via single-step Flow Matching guided by these conditions; and (3) LUT Application, which applies the generated LUT to the full-resolution content image.
\subsection{Position-Agnostic Feature Representation}
To avoid the spatial semantic entanglement and color distribution distortion caused by conventional spatial encoders and image resizing, we propose a position-agnostic architecture. By treating images as unordered color point clouds, this approach effectively decouples pure color statistics from spatial structures.

\noindent\textbf{Random Multi-Scale Sampling.}
Instead of relying on spatial resizing, we treat the input images $I_c$ and $I_s$ as unordered sets of pixels. During training, we employ a random multi-scale sampling strategy, dynamically sampling a varying number of pixels (e.g., 4096, 9216, or 16384) per batch to construct color point clouds $P_c$ and $P_s$. This strategy faithfully preserves the authentic color distribution regardless of the original image aspect ratio, while endowing the model with strong robustness to varying image resolutions and feature densities.

\noindent\textbf{Dual-Level Condition Formulation.}
To provide comprehensive guidance for the subsequent LUT generation, we formulate the extracted pure color features into a dual-level representation: macroscopic and microscopic.

For the macroscopic level, we extract Global Stats to capture the overall color shift. Specifically, we calculate the statistical moments (i.e., mean $\mu$ and standard deviation $\sigma$) of both $P_c$ and $P_s$. We then compute the statistical differences between the style and content point clouds, which are concatenated and mapped via a Multi-Layer Perceptron (MLP) to form the global condition $c_{global} \in \mathbb{R}^{1 \times C}$:
\begin{equation}
    c_{global} = \text{MLP}\big([\mu(P_s) - \mu(P_c), \sigma(P_s) - \sigma(P_c)]\big)
    \label{eq:global_condition}
\end{equation}
This condition provides a macroscopic direction for the overall color transfer.

For the microscopic level, we extract detailed color sequence features to model complex, non-linear color mappings. We utilize two sets of learnable latent queries, $Q_{base}$ and $Q_{style}$, to interact with $P_c$ and $P_s$ independently via cross-attention, extracting the content base tokens $T_{base}$ and style tokens $T_{style}$. To explicitly model the color transformation, we compute the residual $T_{delta} = T_{style} - T_{base}$. Subsequently, learnable type embeddings ($E_{base}$ and $E_{delta}$) are added to distinguish their respective roles. Finally, they are concatenated and processed by a self-attention module to model inter-color dependencies, yielding the sequence tokens $c_{seq} \in \mathbb{R}^{N \times C}$:
\begin{equation}
    c_{seq} = \text{SelfAttn}\big([T_{base} + E_{base}, T_{delta} + E_{delta}]\big)
    \label{eq:seq_condition}
\end{equation}
where $[\cdot, \cdot]$ denotes concatenation, and $N$ is the total number of tokens. This condition dictates the specific mapping rules for fine-grained color clusters.

\subsection{Dual-Conditioned LUT Diffusion}
Given the dual-level conditions $c_{global}$ and $c_{seq}$, we propose a Dual-Conditioned DiT that operates directly within the 3D LUT space. To ensure both training efficiency and high-fidelity inference, we formulate the LUT generation process as an Ordinary Differential Equation (ODE) framework based on Flow Matching \cite{lipmanFLOWMATCHINGGENERATIVE2023}.

\noindent\textbf{Dual-Conditioned 3D DiT.}
Unlike conventional 2D image DiTs, our architecture treats the 3D LUT as a volumetric grid. We first partition the noisy LUT $x_t$ into 3D patches, and then linearly project and flatten them into a token sequence $Z$. This sequence is subsequently augmented with 3D absolute sine-cosine positional embeddings to preserve volumetric structural awareness.

To effectively integrate the dual-level guidance, we introduce a dual-conditioning mechanism within each Transformer block. Specifically, the global condition $c_{global}$ and timestep $t$ are fused into a unified embedding $c$, which is passed through a modulation network to predict the scale $\gamma$, shift $\beta$, and gating $\alpha$ parameters. Concurrently, the sequence tokens $c_{seq}$ is incorporated via cross-attention to provide fine-grained localized color guidance. The forward process of a single dual-conditioned block is formulated as:
\begin{equation}
    \begin{aligned}
        Z_1     & = Z + \alpha_{msa} \odot \text{SelfAttn}(\text{adaLN}(Z, \gamma_{msa}, \beta_{msa})), \\
        Z_2     & = Z_1 + \alpha_{cross} \odot \text{CrossAttn}(\text{LN}(Z_1), c_{seq}, c_{seq}),      \\
        Z_{out} & = Z_2 + \alpha_{mlp} \odot \text{MLP}(\text{adaLN}(Z_2, \gamma_{mlp}, \beta_{mlp})),
    \end{aligned}
    \label{eq:dit_block}
\end{equation}
where $\text{adaLN}(X, \gamma, \beta) = \text{LN}(X) \odot (1 + \gamma) + \beta$, and $\text{LN}$ denotes standard Layer Normalization. Through this interleaved architecture, the network seamlessly couples global stylistic shifts with local color transformations, while maintaining training stability via the adaptive gating mechanism.

\noindent\textbf{Flow Matching Formulation.}
In contrast to conventional multi-step denoising paradigms, Flow Matching constructs straight probability paths, enabling highly efficient single-step inference. Let $x_{id}$ denote the identity LUT. To ensure a robust mapping from a source distribution, we define the base structural prior as $x_0 \sim \mathcal{N}(x_{id}, \sigma^2 \mathbf{I})$, where $\sigma$ controls the noise scale, and let $x_1$ represent the target ground-truth LUT. We construct a probability path via linear interpolation:
\begin{equation}
    x_t = t x_1 + (1 - t) x_0, \quad t \in [0, 1]
    \label{eq:prob_path}
\end{equation}
By taking the derivative with respect to $t$, the corresponding vector field is formulated as the constant residual $v_t = x_1 - x_0$. Our DiT network, parameterized as $v_\theta(x_t, t, c_{global}, c_{seq})$, is designed to predict this straight velocity field.

\subsection{Inference and LUT Application}
During inference, we employ a single-step Euler integration to solve the ODE. Leveraging the straight trajectories constructed by Flow Matching and our dual-conditioning mechanism, the model generates high-fidelity 3D LUTs in a single step, effectively circumventing the computational latency inherent to multi-step diffusion models. Specifically, the predicted target LUT, denoted as $\hat{x}_1$, is directly computed as:
\begin{equation}
    \hat{x}_1 = x_0 + v_\theta(x_0, 0, c_{global}, c_{seq})
\end{equation}

Subsequently, the generated LUT $\hat{x}_1$ is applied to the content image $I_c$ via standard trilinear interpolation. Since 3D LUT application is an inherently resolution-agnostic color mapping operation, it facilitates real-time and memory-efficient stylization for high-resolution images, successfully bypassing the heavy computational overhead typically associated with full-resolution neural processing.

\subsection{Training Objectives}
We optimize our framework using a comprehensive objective function spanning both the LUT and image domains to ensure accurate color transfer and structural robustness. The core objective is the Flow Matching loss $\mathcal{L}_{FM}$, which supervises the DiT to accurately estimate the ODE trajectory via a mean squared error on the velocity predictions:
\begin{equation}
    \mathcal{L}_{FM} = \mathbb{E}_{t, x_0, x_1, c} \left[ \| v_\theta(x_t, t, c) - (x_1 - x_0) \|_2^2 \right]
\end{equation}
where $c$ denotes the combined dual-level conditions. To explicitly enforce precision in the LUT domain, we linearly extrapolate the predicted target LUT $\hat{x}_1 = x_t + (1 - t)v_\theta$ and compute an L1 reconstruction loss $\mathcal{L}_{lut}$ against the ground-truth LUT $x_1$. Furthermore, to guarantee high perceptual quality, we apply $\hat{x}_1$ to the content image and compute an RGB reconstruction loss $\mathcal{L}_{img}$ alongside a CIELAB color space loss $\mathcal{L}_{lab}$ against the ground-truth stylized image, aligning the optimization closely with human visual perception.

Finally, to prevent abrupt color shifts and banding artifacts, we incorporate a Total Variation (TV) loss $\mathcal{L}_{TV}$ to enforce local smoothness within the 3D LUT grid, and a Monotonicity (MN) loss $\mathcal{L}_{MN}$ to preserve relative luminance ordering. The total training objective is formulated as:
\begin{equation}
    \begin{split}
        \mathcal{L}_{total} = & \lambda_{fm} \mathcal{L}_{FM} + \lambda_{lut} \mathcal{L}_{lut} + \lambda_{img} \mathcal{L}_{img} \\
                              & + \lambda_{lab} \mathcal{L}_{lab} + \lambda_{tv} \mathcal{L}_{TV} + \lambda_{mn} \mathcal{L}_{MN}
    \end{split}
    \label{eq:total_loss}
\end{equation}
where $\lambda_{(\cdot)}$ denote the corresponding balancing hyperparameters.

\section{Experiments}
\label{sec:experiments}

\subsection{Experimental Setup}

\noindent\textbf{Datasets.} For a fair comparison with existing methods, we train our model on the MS-COCO \cite{linMicrosoftCOCOCommon2014} dataset, synthesizing training pairs by applying randomly sampled LUTs from a pool of 10,000 collected 3D LUTs. For evaluation, we employ the PhotoNAS \cite{anUltrafastPhotorealisticStyle2020} (40 pairs) and PST50 \cite{gongSALUTSpatialAdaptive2025} (50 pairs) benchmarks. Additionally, the Landscape \cite{afifiHistoGANControllingColors2021} dataset is utilized for feature visualization due to its rich colors.

\noindent\textbf{Baselines.} We compare the proposed PointLUT with representative photorealistic style transfer methods that are publicly available. Specifically, all selected baselines are capable of generating 3D LUTs: NLUT \cite{chenNLUTNeuralbased3D2023}, D-LUT \cite{liDLUTPhotorealisticStyle2025}, SA-LUT \cite{gongSALUTSpatialAdaptive2025}, DLUT-VCG \cite{shinVideoColorGrading2025}, and StatLUT \cite{wangMultimodal3DLUT2026}. To ensure a fair comparison, we evaluate these methods using the official implementations provided by the authors.

\noindent\textbf{Evaluation Metrics.}
Since traditional metrics (e.g., PSNR, LPIPS) often misalign with human perception in photorealistic style transfer, we adopt the evaluation protocol from \citet{keNeuralPresetColor2023}. It utilizes Style Similarity ($\mathcal{S}_{\text{style}}$) for global color distribution alignment and Content Similarity ($\mathcal{S}_{\text{content}}$) via LDC-based \cite{soriaLdcLightweightDense2022} SSIM for structure preservation. Both are normalized to $[0, 1]$.

Previous works typically evaluate overall performance using a weighted sum of these metrics. However, an identity mapping can achieve a perfect $\mathcal{S}_{\text{content}} = 1$ and a non-zero $\mathcal{S}_{\text{style}}$, leading to an overestimated overall score without performing actual style transfer. To address this, we propose Effective Style Gain (ESG):
\begin{equation}
    \text{ESG} = (\mathcal{S}_{\text{style}} - \mathcal{S}_{\text{style}}^{\text{id}}) \times \mathcal{S}_{\text{content}}
    \label{eq:esg}
\end{equation}
where $\mathcal{S}_{\text{style}}^{\text{id}}$ is the style similarity of the identity LUT. By subtracting this baseline, ESG zeros out the identity mapping score, strictly measuring the effective style improvement while preserving content.

For deployment efficiency, we report the LUT generation time. We omit the LUT application time, as applying a standard 3D LUT incurs an identical constant cost across all methods. Additionally, we conduct a subjective user study to evaluate human perceptual preference.

\noindent\textbf{Implementation Details.}
Implemented in PyTorch, our model is trained on 8 NVIDIA A800 GPUs. During data preparation, we dynamically sample $N \in \{4096, 9216, 16384\}$ pixels per image (equivalent to $64^2$, $96^2$, and $128^2$ spatial resolutions) for each iteration. During inference, we fix the sampling size to $128^2$. The network comprises a conditioner with 32 learnable queries and a 6-block DiT (hidden size 256, 8 heads) to predict a $16^3$ 3D LUT. For Flow Matching, we sample $t \sim \text{Beta}(1.0, 3.0)$ to bias training toward early timesteps (near $t=0$), optimizing the departure from the identity mapping with an initial noise scale of $0.01$. We optimize the framework using AdamW (weight decay $10^{-4}$) for 100 epochs (including 5 warm-up epochs) with a total batch size of 512 (64 per GPU). The learning rate is cosine-annealed from $10^{-4}$ to $10^{-7}$. Finally, the loss weights are empirically set to $\lambda_{fm}=10$, $\lambda_{img}=1$, $\lambda_{lab}=2$, $\lambda_{lut}=1$, $\lambda_{TV}=2$, and $\lambda_{MN}=5$.

\begin{figure*}[t]
    \centering
    \includegraphics[width=0.98\textwidth]{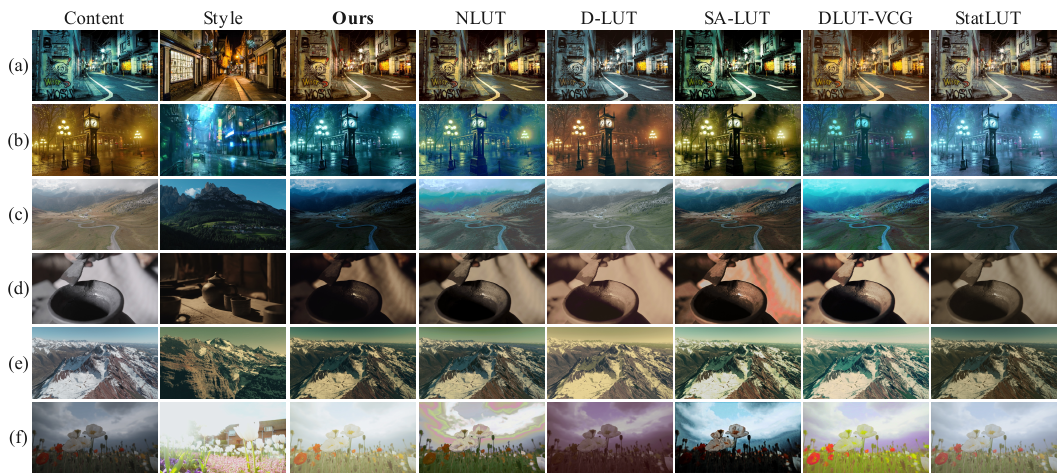}
    \caption{Qualitative comparison of photorealistic style transfer. Compared to existing methods that suffer from spatial artifacts or color banding, PointLUT achieves accurate, cluster-aware color mapping while strictly preserving the high-frequency structural details of the content image.}
    \label{fig:qualitative_overall}
\end{figure*}

\subsection{Qualitative Results}
Figure \ref{fig:qualitative_overall} visually compares PointLUT with state-of-the-art baselines. Existing methods struggle to balance color accuracy and structural preservation: D-LUT and SA-LUT often produce inaccurate color mappings (e.g., erroneous warm tones in row b, red corruptions in row d), NLUT and DLUT-VCG introduce severe spatial artifacts and color banding in smooth regions (row f), and StatLUT tends to under-stylize. Conversely, PointLUT achieves accurate, cluster-aware stylization without spatial degradation. Benefiting from our dual-conditioned DiT, it perfectly captures complex target aesthetics while strictly preserving high-frequency details and natural gradients.

\begin{table}[t]
    \centering
    \caption{Quantitative and subjective comparison with state-of-the-art methods. We report the Overall Content Similarity, Style Similarity, ESG, User Preference rate, and LUT Generation Time. The best results are highlighted in \textbf{bold}, and the second best are \underline{underlined}. PointLUT (Ours) demonstrates significant advantages. $^*$Indicates methods that incur significant additional optimization overhead.}
    \label{tab:quantitative}
    \resizebox{\linewidth}{!}{
        \begin{tabular}{lccccc}
            \toprule
            \textbf{Method} & \textbf{Con. Sim. $\uparrow$} & \textbf{Sty. Sim. $\uparrow$} & \textbf{ESG $\uparrow$} & \textbf{User Pref. (\%) $\uparrow$} & \textbf{LUT Gen. Time (ms) $\downarrow$} \\
            \midrule
            Identity        & \textbf{1.00}                 & 0.42                          & 0.00                    & -                                   & -                                        \\
            \midrule
            NLUT            & 0.70                          & 0.82                          & 0.28                    & 10.3                                & 407.50$^*$                               \\
            D-LUT           & 0.72                          & 0.51                          & 0.07                    & 4.8                                 & 508.05$^*$                               \\
            SA-LUT          & 0.71                          & 0.55                          & 0.10                    & 5.2                                 & 199.43                                   \\
            DLUT-VCG        & 0.68                          & 0.61                          & 0.13                    & 4.6                                 & 1565.62                                  \\
            StatLUT         & \underline{0.74}              & \underline{0.82}              & \underline{0.29}        & \underline{19.8}                    & \underline{32.94}                        \\
            \textbf{Ours}   & 0.70                          & \textbf{0.90}                 & \textbf{0.34}           & \textbf{55.3}                       & \textbf{13.98}                           \\
            \bottomrule
        \end{tabular}
    }
\end{table}

\subsection{Quantitative Results}

We comprehensively evaluate our method against state-of-the-art baselines using Content Similarity, Style Similarity, and ESG to assess the stylization trade-off, followed by User Preference and LUT Generation Time. The quantitative results are summarized in Table~\ref{tab:quantitative}. All reported quantitative results are based on a single training run.

\noindent\textbf{Stylization Quality.} While Identity mapping yields perfect content preservation but zero ESG, recent methods like StatLUT \cite{wangMultimodal3DLUT2026} and NLUT \cite{chenNLUTNeuralbased3D2023} improve color mapping but fail to capture full target distributions. In contrast, PointLUT achieves the highest Style Similarity (0.90) and the highest overall ESG (0.34), surpassing the second-best StatLUT by a large margin. This demonstrates our model's superior capability in transferring complex aesthetics while maintaining the most favorable trade-off between effective stylization and structural integrity.

\begin{figure}[t]
    \centering
    \includegraphics[width=0.9\columnwidth]{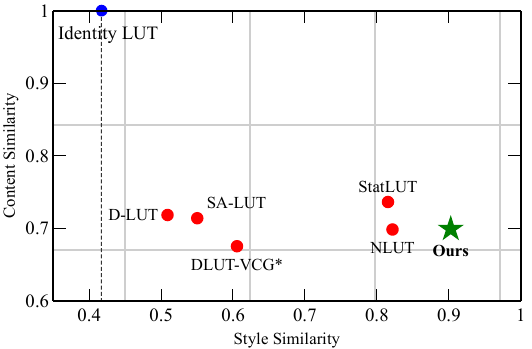}
    \caption{Performance trade-off between Content and Style Similarity. PointLUT (Ours) achieves the most favorable trade-off between aggressive stylization and structural fidelity.}
    \label{fig:quantitative}
\end{figure}

\noindent\textbf{Performance Trade-off.} Figure~\ref{fig:quantitative} further visualizes this performance trade-off. PointLUT pushes the boundary significantly towards higher style accuracy (0.90) while maintaining highly competitive content preservation (0.70). This confirms that our position-agnostic representation successfully prevents the severe spatial degradation common in aggressive color transfer methods.

\noindent\textbf{User Study.} To assess human perceptual preference, we conducted a blind study with 50 evaluators on 20 random content-style pairs. Evaluators selected the best result among the 6 evaluated methods presented in random order, based on style consistency and artifact-free content preservation. PointLUT achieves the highest preference rate of 55.3\% (Table~\ref{tab:quantitative}), significantly outperforming the second-best StatLUT (19.8\%) and strongly corroborating our objective findings.

\noindent\textbf{Computational Efficiency.} Beyond superior visual quality, PointLUT exhibits exceptional computational efficiency. It achieves the fastest LUT generation time (13.98 ms), over twice as fast as StatLUT (32.94 ms). Furthermore, unlike NLUT and D-LUT, which require massive per-style optimization overheads (measured in seconds), our feed-forward approach requires no extra optimization, making it highly practical for real-time deployment.

\begin{figure}[t]
    \centering
    \includegraphics[width=\linewidth]{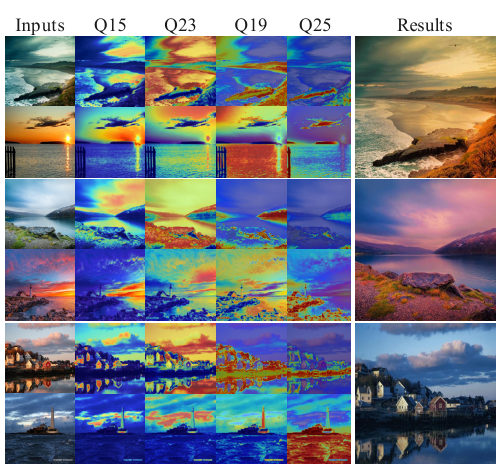}
    \caption{Visualization of cross-attention maps for several representative learnable queries. Without explicit spatial supervision, our position-agnostic queries implicitly align corresponding color clusters and luminance levels between content and style images, enabling precise, distribution-aware color transfer.}
    \label{fig:token_vis}
\end{figure}

\subsection{Feature Visualization and Interpretability}
\label{sec:visualization}

To gain deeper insights into the inner workings of PointLUT and elucidate its ability to achieve precise, artifact-free color mapping, we visualize the cross-attention maps associated with the learnable queries. Specifically, we project these attention weights back onto the spatial dimensions of both the content and style images. As clearly illustrated in Figure \ref{fig:token_vis}, our model exhibits a remarkable property: implicit photometric and luminance alignment.

Interestingly, despite operating on position-agnostic color points without explicit spatial or semantic supervision, the network automatically learns to decompose the global color gamut into distinct, well-aligned tonal zones. The visualization demonstrates that individual queries specialize in specific color distributions and exposure levels, which naturally correspond to distinct photographic elements:

\begin{itemize}
    \item \textbf{Query 15 (Peak Highlights):} Highly responsive to the highest luminance values in the color space, which typically manifest spatially as light sources, bright atmospheric scattering, or strong specular reflections.
    \item \textbf{Query 23 (High-Key Ambient Tones):} Captures broad, high-luminance color distributions. Spatially, these tones are often associated with expansive background elements, such as the sky or overall environmental lighting.
    \item \textbf{Query 19 (Mid-tone Variations):} Attends to mid-range luminance and complex hue variations. In the image domain, these color clusters frequently map to textured regions, natural materials, or foreground landscapes.
    \item \textbf{Query 25 (Low-Key Shadows):} Targets the darkest color clusters within the gamut, effectively isolating low-luminance pixels that naturally correspond to shaded areas, silhouettes, and unlit regions.
\end{itemize}

This precise, cross-image tonal correspondence is the fundamental driver behind the success of our method. Since these learnable queries accurately align the corresponding luminance bands and color clusters between the content and style images, PointLUT effectively performs distribution-aware color transfer. For instance, it can map the vivid hues of a sunset style strictly to the high-key highlight pixels of the content image, while applying appropriate cool, dark tones to the low-key shadow regions. This elucidates how our position-agnostic method robustly transfers complex lighting styles without causing global color washing, thereby naturally preserving the underlying structural fidelity through accurate color-space mapping.

\begin{table}[t]
    \centering
    \caption{Ablation studies of PointLUT components evaluated by the ESG metric. Default configurations are marked in bold.}
    \label{tab:ablation}
    \resizebox{\linewidth}{!}{
        \begin{tabular}{lc lc}
            \toprule
            \textbf{Configuration}                                         & \textbf{ESG $\uparrow$}                                & \textbf{Configuration}                               & \textbf{ESG $\uparrow$} \\
            \midrule
            \multicolumn{2}{l}{\textit{(a) Pixel Sampling Strategy}}       & \multicolumn{2}{l}{\textit{(d) Query Number}}                                                                                           \\
            \quad \textit{- Linear Resizing}                               &                                                        & 16                                                   & 0.331                   \\
            \quad \quad $64\times64$                                       & 0.330                                                  & \textbf{32 (Ours)}                                   & \textbf{0.339}          \\
            \quad \quad $128\times128$                                     & 0.334                                                  & 64                                                   & 0.337                   \\
            \quad \quad $256\times256$                                     & 0.335                                                  & 128                                                  & 0.331                   \\
            \cmidrule(l){3-4}
            \quad \textit{- Random Sampling}                               &                                                        & \multicolumn{2}{l}{\textit{(e) Condition Injection}}                           \\
            \quad \quad $64\times64$                                       & 0.338                                                  & Global Only (adaLN)                                  & 0.244                   \\
            \quad \quad \textbf{$\mathbf{128\times128}$ (Ours)}            & \textbf{0.339}                                         & Sequence Only (Cross-Attn)                           & 0.328                   \\
            \quad \quad $256\times256$                                     & 0.337                                                  & \textbf{Dual-Conditioned (Ours)}                     & \textbf{0.339}          \\
            \cmidrule(r){1-2} \cmidrule(l){3-4}
            \multicolumn{2}{l}{\textit{(b) Feature Extraction Method}}     & \multicolumn{2}{l}{\textit{(f) Loss Functions}}                                                                                         \\
            VGG-based Extractor                                            & 0.081                                                  & $\mathcal{L}_{fm}$                                   & 0.295                   \\
            Global Average Pooling                                         & 0.288                                                  & + $\mathcal{L}_{lut}$                                & 0.300                   \\
            \textbf{Position-Agnostic (Ours)}                              & \textbf{0.339}                                         & + $\mathcal{L}_{img}, \mathcal{L}_{lab}$             & 0.324                   \\
            \cmidrule(r){1-2}
            \multicolumn{2}{l}{\textit{(c) Query Formulation \& Encoding}} & + $\mathcal{L}_{TV}, \mathcal{L}_{MN}$ \textbf{(Full)} & \textbf{0.339}                                                                 \\
            Indep. Queries, w/ PE                                          & 0.154                                                  &                                                      &                         \\
            Shared Queries, w/o PE                                         & 0.319                                                  &                                                      &                         \\
            \textbf{Indep. Queries, w/o PE (Ours)}                         & \textbf{0.339}                                         &                                                      &                         \\
            \bottomrule
        \end{tabular}
    }
\end{table}

\subsection{Ablation Studies}
\label{sec:ablation}

To validate our core designs, we conduct extensive ablation studies. Quantitative results, measured by the ESG metric, are summarized in Table \ref{tab:ablation}.

\begin{figure}
    \centering
    \includegraphics[width=0.9\columnwidth]{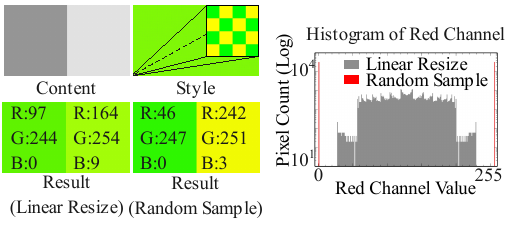}
    \caption{A toy simulation comparing downsampling strategies. Linear resizing blends high-frequency color transitions, introducing out-of-distribution intermediate colors (gray histogram). Conversely, random sampling preserves the authentic discrete color peaks (red lines).}
    \label{fig:simulation}
\end{figure}

\noindent\textbf{Random Sampling vs. Linear Resizing.}
Table \ref{tab:ablation}a compares random pixel sampling against conventional linear resizing. Across all resolutions, random sampling consistently excels. As shown in Figure \ref{fig:simulation}, linear resizing acts as a spatial low-pass filter. For images with sharp color transitions, interpolation blends adjacent pixels, introducing out-of-distribution intermediate colors (gray histogram). Conversely, random sampling extracts discrete pixels directly, faithfully preserving the authentic color gamut and sharp original peaks (red lines) without spatial averaging. Empirically, fixing the sampling resolution To $128\times128$ pixels during inference strikes the optimal balance between color diversity and computational efficiency.

\noindent\textbf{Position-Agnostic Architecture.}
We then evaluate feature extraction paradigms (Table \ref{tab:ablation}b) and positional encodings (Table \ref{tab:ablation}c). Replacing our position-agnostic module with a VGG-based \cite{simonyanVeryDeepConvolutional2015} spatial extractor drastically drops the ESG to 0.081. Similarly, injecting Positional Encoding (PE) into learnable queries degrades the ESG to 0.154. Since 3D LUTs inherently perform spatially-independent color mapping, introducing spatial convolutions (VGG) or coordinates (PE) forces the network to entangle pure color statistics with rigid spatial locations, causing severe spatial semantic leakage. By explicitly discarding spatial priors, our position-agnostic design successfully isolates pure color distributions, achieving the highest ESG of 0.339.

\noindent\textbf{Query Formulation and Number.}
Table \ref{tab:ablation}c shows that independent queries for content and style images (ESG 0.339) outperform shared queries (ESG 0.319). In photorealistic style transfer, content and style images play asymmetric roles: the former provides the base color distribution, while the latter defines the target palette. Forcing shared embeddings compromises the feature space. Independent queries allow the network to explicitly decouple source and target distributions. Building on this, Table \ref{tab:ablation}d demonstrates that 32 queries yield the best performance. Fewer queries (16) lack representational capacity, while excessive queries (128) introduce redundancy. This optimal configuration ensures clean, highly expressive guidance for the DiT.

\noindent\textbf{Condition Injection Mechanism.}
Table \ref{tab:ablation}e evaluates strategies for injecting color conditions into the DiT. Relying solely on global conditioning via adaLN yields a suboptimal ESG of 0.244, as a single vector struggles to convey fine-grained color distributions. Conversely, sequence-only conditioning via Cross-Attention improves performance to 0.328 through detailed token-to-token interactions. Our dual-conditioned approach, synergizing the global stylistic context of adaLN with the local mapping of Cross-Attention, achieves the best result (ESG 0.339). This confirms that both macro-level statistics and micro-level mappings are essential for accurate 3D LUT generation.

\noindent\textbf{Loss Functions.}
Finally, Table \ref{tab:ablation}f validates our progressive loss formulation. Starting from a baseline trained solely with the Flow Matching loss ($\mathcal{L}_{fm}$, ESG 0.295), sequentially adding the LUT reconstruction loss ($\mathcal{L}_{lut}$) and image-level color losses ($\mathcal{L}_{img}, \mathcal{L}_{lab}$) significantly improves color matching. The final inclusion of smoothness and monotonicity regularizations ($\mathcal{L}_{TV}, \mathcal{L}_{MN}$) effectively prevents color banding, pushing the model to its peak performance (ESG 0.339) and ensuring robust 3D LUT generation.

\section{Conclusion}
\label{sec:conclusion}

In this paper, we propose PointLUT, a novel generative framework that resolves the persistent trade-off between aggressive color stylization and spatial structural integrity. By reformulating images as unordered color point clouds, our position-agnostic architecture explicitly decouples color statistics from spatial priors, thereby eliminating semantic leakage. Furthermore, we introduce a Dual-Conditioned DiT that operates directly within the 3D LUT space. Driven by Flow Matching, it enables high-fidelity, single-step LUT generation with interpretable, cluster-aware color control. Extensive evaluations demonstrate that PointLUT significantly outperforms state-of-the-art methods across quantitative metrics and human perceptual preference, providing an elegant and real-time solution for high-resolution photorealistic style transfer.

Despite its strong performance, our method has a fundamental limitation inherited from standard 3D LUTs: it applies a globally consistent color transformation. Consequently, PointLUT may struggle with spatially-varying local stylization, where identical source colors require divergent target mappings depending on their semantic contexts. In future work, we plan to explore spatially-adaptive LUT mechanisms to enable localized, context-aware style transfer while preserving the real-time efficiency of our current framework.

\bibliography{ref}

\end{document}